\documentclass[sigconf,balance=false]{acmart}

\usepackage{multirow}
\usepackage{colortbl}
\usepackage{array}
\usepackage{makecell}
\usepackage{fontawesome5}
\usepackage[T1]{fontenc}
\usepackage[utf8]{inputenc}

\definecolor{hardred}{RGB}{255,235,235}
\definecolor{midyellow}{RGB}{255,248,220}
\definecolor{easyblue}{RGB}{232,242,255}

\setcopyright{none}
\renewcommand\footnotetextcopyrightpermission[1]{}

\begin{document}
\title[Difficulty-Aware Visual Preference Evaluation]{Where Preference Signals Vanish: A Difficulty-Aware Diagnosis of Visual Preference Evaluation}

\author{Fengxian Ji}
\email{fengxian.ji@mbzuai.ac.ae}
\affiliation{%
  \institution{MBZUAI}
  \country{United Arab Emirates}
}

\author{Haoran Qin}
\affiliation{%
  \institution{Northeastern University}
  \country{China}
}

\author{Taipu Hu}
\affiliation{%
  \institution{Northeastern University}
  \country{China}
}

\author{Jinri Guo}
\affiliation{%
  \institution{Northeastern University}
  \country{China}
}
\author{Yuke Li}
\affiliation{%
  \institution{Northeastern University}
  \country{China}
}

\author{Jingpu Yang}
\email{jingpuyang290@gmail.com}
\affiliation{%
  \institution{Institute of Automation, Chinese Academy of Sciences}
  \country{China}
}

\author{Junhong Liang}
\email{junhong.liang@mbzuai.ac.ae}
\affiliation{%
  \institution{MBZUAI}
  \country{United Arab Emirates}
}

\author{Fan Zhang}
\email{zhang.fan@mbzuai.ac.ae}
\affiliation{%
  \institution{MBZUAI}
  \country{United Arab Emirates}
}

\author{Zhuohan Xie}
\authornote{Corresponding author.}
\email{zhuohan.xie@mbzuai.ac.ae}
\affiliation{%
  \institution{MBZUAI}
  \country{United Arab Emirates}
}

\renewcommand{\shortauthors}{Ji et al.}

\begin{abstract}
Visual preference evaluation is a key component in aligning text-to-image models with human preferences. However, dataset-level aggregate scores can conceal performance differences across image-pair difficulty levels and the availability of definite reference preferences. To address this limitation, we propose \textbf\textit{{VisPrefDiag}}, an instance-level, difficulty-aware diagnostic framework that analyzes visual preference evaluation in terms of instance difficulty, evaluator performance, and challenging cases. It comprises three components: (1) \textbf\textit{{VisPrefDiag-Stratify}}, which first defines operational Hard/Mid/Easy regions using benchmark rank gaps and then examines difficulty under explicit annotations in two source subsets, retaining their respective difficulty criteria; (2) \textbf\textit{{VisPrefDiag-Eval}}, which compares evaluators, judging strategies, and model scales across difficulty levels, while reporting the coverage of resolved reference preferences; and (3) \textbf\textit{{VisPrefDiag-Probe}}, which examines annotator-reported reasons for unresolved judgments and how evaluator output margins and held-out probability prediction quality vary with difficulty.
We analyze 6,399 ImageReward pairs, 4,453 human-annotated units, and 1,500 Pick-a-Pic pairs. HPSv2 accuracy drops from 76.96\% (Easy) to 60.56\% (Hard). Easy exceeds Hard across all 15 human-subset and 11 Pick-a-Pic VLM configurations. Resolved A/B coverage falls from 87.2\% (Easy) to 30.1\% (Hard) in the human subset. Among raw unresolved judgments, 89.2\% report visible differences without a clear winner, comparable flaws, or cross-dimensional trade-offs. One evaluator shows higher Brier score and log loss on Hard than Easy pairs. These results support reporting stratified performance, reference coverage, and probability prediction quality.
Code:
\href{https://github.com/FengxianJi/VisPrefDiag}{\faGithub}.
\end{abstract}

% \ccsdesc[500]{Computing methodologies~Computer vision}
% \ccsdesc[300]{Computing methodologies~Machine learning}
% \keywords{Visual Preference Evaluation, Difficulty-Aware Evaluation, Hard Instance Gap, Feature-Gap Collapse}
\maketitle
\pagestyle{plain}
\thispagestyle{plain}

\begin{figure}[t]
\centering
\includegraphics[width=\columnwidth]{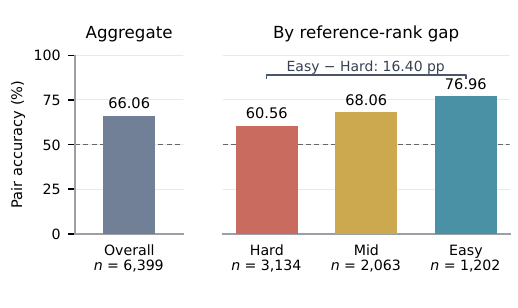}
\caption{\textbf{Aggregate performance masks difficulty-conditioned differences.} HPSv2 PairAcc on ImageReward, shown overall and by reference-rank gap. All bars use the same evaluation protocol and a shared scale; $n$ denotes pair counts. The dashed line marks the 50\% chance reference.}
\Description{Two panels show overall HPSv2 accuracy of 66.06 percent and Hard, Mid, and Easy accuracies of 60.56, 68.06, and 76.96 percent. Easy exceeds Hard by 16.40 percentage points.}
\label{fig:intro_motivation}
\end{figure}

\section{Introduction}
Reliable visual preference evaluation is essential for comparing text-to-image systems and aligning their outputs with human preferences~\cite{li2024aligning}. Collecting human preference annotations is costly~\cite{wu2024multimodal}, motivating automatic evaluators and reusable evaluation tools~\cite{hall2024evalgim}. ImageReward learns a reward function from expert ratings and rankings~\cite{xu2023imagerewardlearningevaluatinghuman}; HPSv2 learns a preference scoring model from pairwise choices~\cite{wu2023human}; and PickScore learns from choices collected through the Pick-a-Pic application~\cite{kirstain2023pick}. Multimodal models further support language-based image assessment and comparison~\cite{wu2024multimodal,wu2024towards}. As these tools inform model selection and optimization, their own reliability becomes an evaluation problem: does strong aggregate agreement with human preferences imply reliable judgments across different kinds of image pairs?

Visual preference evaluation commonly summarizes agreement through preference-prediction accuracy or rank correlation~\cite{kirstain2023pick,tu2025automatic}, although evaluators elicit preferences in different ways. Score-based models assign values to individual images~\cite{xu2023imagerewardlearningevaluatinghuman,wu2023human}; multimodal approaches also support direct visual comparisons~\cite{wu2024towards} and reasoning-augmented quality assessments~\cite{tu2025automatic}. Figure~\ref{fig:intro_motivation} illustrates the limitation of such summaries: HPSv2's aggregate accuracy conceals a 16.40-percentage-point Easy--Hard difference under the same reference-rank partition. An aggregate result therefore leaves three questions unresolved. First, does performance persist when reference preferences are only weakly separated? Second, how many difficult comparisons admit a definite reference direction in the first place? Third, when decisions become less reliable, do evaluator margins and probability predictions reflect that change? Addressing these questions requires examining the conditions behind the aggregate score, rather than treating it as a complete account of evaluator behavior.

Such an examination faces two connected challenges: characterizing difficulty without circularity and diagnosing behavior within the resulting regions. For the first, benchmark rank separation offers a reproducible reference-side coordinate, but adjacent ranks need not imply human disagreement. Rich human feedback distinguishes text--image misalignment, implausibility, and aesthetic quality~\cite{liang2024rich}, motivating attention to the different dimensions involved in a preference judgment. Explicit difficulty judgments provide another view: images may appear similar, exhibit competing strengths, or contain comparable defects. These situations cannot be reduced to the evaluator's own score gap without making the definition depend on the model being assessed. For the second, reproducible human evaluation requires explicit protocols and annotation-quality assessment~\cite{otani2023toward}; low accuracy on difficult instances must likewise be interpreted alongside reference availability and model output behavior. Unresolved human choices, tied model scores, and confidently incorrect decisions represent different situations; moreover, our directional metrics exclude unresolved references. For example, one image may follow the prompt more closely while the other has fewer artifacts. Detecting these differences does not determine their relative importance for preference. This distinction motivates separating reference resolvability from evaluator discrimination, rather than attributing every difficult comparison to weak visual perception. A useful diagnosis must therefore connect reference-based stratification with explicit annotations, then examine performance, coverage, and output behavior while preserving their distinct meanings.

We introduce \textbf{VisPrefDiag}, an instance-level diagnostic framework that follows this progression. \textbf{VisPrefDiag-Stratify} first decomposes ImageReward rankings into image pairs and defines operational Hard/Mid/Easy regions by reference-rank gaps. We next examine whether the hard-instance gap also appears under explicit difficulty labels in a diagnostic benchmark with two source subsets: 4,453 human-annotated comparison units and 1,500 Pick-a-Pic comparisons with machine-assisted difficulty labels. Each source retains its own difficulty criteria. \textbf{VisPrefDiag-Eval} compares reward models and VLM judging strategies across these regions, reporting resolved-reference coverage alongside directional performance. \textbf{VisPrefDiag-Probe} describes recorded human reasons and response confidence, examines evaluator output margins, and assesses one evaluator's probability predictions on held-out annotation sessions. On 6,399 ImageReward pairs, HPSv2 accuracy decreases from 76.96\% on Easy to 60.56\% on Hard. The two annotated source subsets show the same Easy-over-Hard direction for all 15 and all 11 complete VLM configurations, respectively; their interfaces differ, so this is descriptive cross-source replication. In the human subset, resolved A/B coverage falls from 87.2\% on Easy to 30.1\% on Hard. Together with the margin and probability analyses, these findings motivate difficulty-conditioned reporting without identifying a single cause of failure.

Our contributions are threefold. (1) \textbf{Difficulty-aware instance stratification:} we establish traceable pair-level partitions and organize an annotated benchmark with two source subsets, retaining their respective preference references, difficulty criteria, and annotation provenance. (2) \textbf{Difficulty-conditioned empirical evaluation:} we characterize the hard-instance gap across reward models, VLM judges, judging strategies, and backbone scales, and examine its descriptive cross-source replication alongside resolved-reference coverage. (3) \textbf{Hard-instance diagnosis:} we analyze human judgment patterns, evaluator output margins, and session-held-out probability predictions, and examine how benchmark composition affects retained-set accuracy, estimation precision, and ranking stability. These contributions support interpreting evaluator performance in terms of the comparisons and reference coverage on which it is measured.

\section{Related Work}
\noindent\textbf{Visual preference evaluators.} Existing evaluators turn visual evidence into scores through different supervision and output interfaces. ImageReward, HPSv2, and PickScore learn from preference feedback~\cite{xu2023imagerewardlearningevaluatinghuman,wu2023human,kirstain2023pick}; Q-Align and VQAscore use language levels and image-to-text generation~\cite{wu2023q,lin2024evaluating}. Alignment and perceptual-quality methods provide related signals~\cite{hessel2021clipscore,talebi2018learned,ba2025enhancing}, supported by vision--language representations and alignment evaluation~\cite{li2023blip,yarom2023you}.
Hierarchical VLM-based rewards have also been explored for preference alignment in text rendering~\cite{cui2026textalign}.
Their overall predictive agreement motivates deployment, but does not establish reliable decisions in every comparison region. These approaches develop scoring capabilities; VisPrefDiag examines where their agreement with reference preferences weakens across instance difficulty.

\noindent\textbf{Judging strategies and interfaces.} Changing elicitation can change evaluator behavior: grading scales affect judge agreement~\cite{li2026grading}, while reasoning and self-feedback motivate inference-time strategies~\cite{yao2022react,shinn2023reflexion}. 
Systematic judging biases have also been identified in scientific idea evaluation, where stylistic variation affects LLM-based scores and rankings~\cite{ji2026stylewins}.
Debate studies address reasoning and fake-news assessment~\cite{du2023improving,liu2025truth,li2026m3madbench}; auction mechanisms appear in image generation~\cite{sun2025bidding,shim2024bid}, and sentence-level rewards address language-model alignment~\cite{qiu2025sentence}. Surveys of agentic systems and multi-agent reinforcement learning provide broader design context~\cite{abou2025agentic,cheruiyot2025survey}. These adjacent settings motivate interfaces without establishing visual preference gains. We examine whether tested strategies retain their performance on difficult comparisons, preserving each interface's task scope. Stratified evaluation therefore complements aggregate comparisons of elicitation strategies.

\noindent\textbf{Human judgments and difficulty.} Rich feedback exposes multiple evaluation dimensions~\cite{liang2024rich,gao2025sa}, while standardized protocols support reproducible human evaluation~\cite{otani2023toward}. PieAPP and BAPPS/LPIPS already study human pairwise perceptual judgments~\cite{ji2026marketimage,ji-etal-2026-servimage}; aesthetic assessment also involves subjective preferences~\cite{goree2021does,iigaya2021aesthetic,parraga2025aesthetics}. Studies of painting markets further connect valuation to color, emotion, and social context~\cite{ma2022colors,lee2024social}, without directly characterizing generated-image difficulty.
Related task-specific diagnostics examine VLM limitations in visual text understanding~\cite{zhang-etal-2026-revico} and fine-grained state grounding for GUI agents~\cite{ji-etal-2026-finestate}.
Our focus is evaluator behavior under explicit difficulty conditions. We distinguish reference-rank separation from annotated difficulty, retaining source-specific criteria and reporting resolved-reference coverage. Response confidence, annotator disagreement, and evaluator probability are separate quantities: our probability analysis predicts resolved reference labels, not population human preference distributions.

\section{VisPrefDiag Framework}
\label{sec:VisPrefDiag_Framework}
\label{sec:Problem Formulation}
\begin{figure*}[t]
\centering
\includegraphics[width=\textwidth]{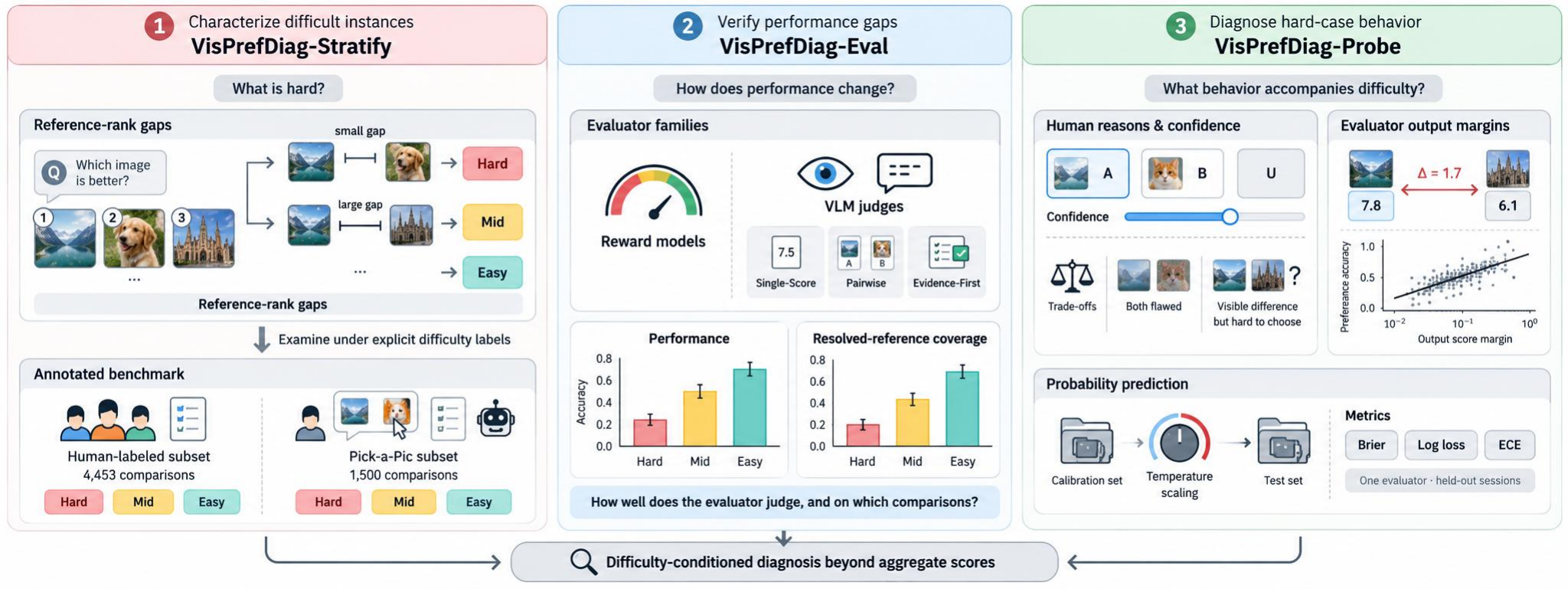}
\caption{\textbf{Overview of VisPrefDiag.} Stratify defines reference-rank-gap regions and examines explicit difficulty labels in two annotated source subsets. Eval compares evaluator performance alongside resolved-reference coverage. Probe describes human reasons and confidence, examines output margins, and evaluates one evaluator's probabilities on held-out sessions. Source-specific difficulty criteria remain distinct. Example images, scores, curves, bars, and error bars are schematic, not empirical measurements or estimated confidence intervals.}
\Description{Three panels show reference-rank stratification and two annotated source subsets, difficulty-conditioned evaluator performance and reference coverage, and diagnosis through human judgments, output margins, and held-out probability predictions.}
\label{fig:visprefdiag_framework}
\end{figure*}

Figure~\ref{fig:visprefdiag_framework} summarizes VisPrefDiag, which follows the diagnostic progression in the Introduction: establish reference-side difficulty regions, examine whether the performance gap repeats under explicit difficulty annotations, and characterize evaluator behavior within those regions. The analysis unit is a pair $p=(q,I_A,I_B)$ comprising a prompt and two images. A reference label $r_p\in\{A,B,U\}$ records a preferred side or an unresolved choice. Group-ranked benchmarks supply pair directions through their reference ranks; annotated comparisons retain their source-specific preference labels. We separate reference information, difficulty criteria, and evaluator outputs throughout the analysis.

\subsection{VisPrefDiag-Stratify: Instance Difficulty}
\label{sec:instance-decomposition}
\noindent\textbf{Reference-rank stratification.}
For each ImageReward prompt group, we enumerate unordered image pairs with different reference ranks. We compress the distinct ranks into consecutive levels $\ell_i$, preserving their order and ties, and define
\begin{equation}
d(I_i,I_j)=|\ell_i-\ell_j|.
\label{eq:benchmark_rank_gap}
\end{equation}
The operational difficulty partition is
\begin{equation}
\operatorname{bin}(I_i,I_j)=
\begin{cases}
\text{Hard}, & d(I_i,I_j)=1,\\
\text{Mid}, & d(I_i,I_j)=2,\\
\text{Easy}, & d(I_i,I_j)\geq 3.
\end{cases}
\label{eq:difficulty_split}
\end{equation}
This reference-side coordinate tests whether aggregate performance conceals differences between adjacent and more separated reference levels. It does not use the evaluated model's scores to define difficulty, and it does not estimate human disagreement. Equal-rank pairs are excluded from this directional analysis.

\noindent\textbf{Annotated benchmark and data units.}
We next examine whether the gap appears under explicit difficulty labels using one diagnostic benchmark with two source subsets. Each item is a prompt--image-pair question; annotation records remain separate from question-level evaluator predictions. The human source, PrefHardBench, contains 4,773 response records over 4,453 questions in 426 sessions. Respondents give an A/B/U choice, 1--5 response confidence, and reasons; the release additionally supplies human-assigned Hard/Mid/Easy labels and adjudicated answers for 309 repeated questions. The supplied difficulty labels are not reconstructed from response confidence. Detailed fields and statistics are given in Appendix~\ref{app:prefhard_data}.

\noindent\textbf{Reference construction and source roles.}
For each human-source question, we use its first CSV record and take the adjudicated answer when it is A/B/U, otherwise the raw choice. This yields 2,082 resolved A/B questions and 2,371 U questions. The Pick-a-Pic source contains 1,500 comparisons with existing user-choice references; GPT-5.5 supplies difficulty and reason annotations without seeing the reference choices or selection scores. Its generated A/B/Tie choices are stored separately, not substituted for user references. Sampling pools and difficulty counts appear in Section~\ref{sec:Dataset_Construction} and Table~\ref{tab:benchmark_composition}. 

\subsection{VisPrefDiag-Eval: Conditional Performance}
\noindent\textbf{Evaluator outputs.}
Reward models provide native image scores. The human-subset VLM audit uses Single-Score, Pairwise, and Evidence-First Reasoning: models score candidates separately, choose between them directly, or state evidence before choosing. Other source-specific interfaces retain their task definitions. For numeric outputs, write $z_p=s_A-s_B$; for winner-only outputs, encode A/B/tie as $z_p=+1/-1/0$. The latter encoding supports directional metrics but is not a continuous confidence estimate.

\noindent\textbf{Reference coverage and accuracy.}
For source $s$ and difficulty region $h$, let $\mathcal{D}_{s,h}$ contain all comparison units and $\mathcal{R}_{s,h}\subseteq\mathcal{D}_{s,h}$ contain resolved A/B references. We report coverage $C_{s,h}=|\mathcal{R}_{s,h}|/|\mathcal{D}_{s,h}|$ alongside performance on $\mathcal{R}_{s,h}$. Set $y_p=+1$ for an A reference and $y_p=-1$ for B, giving the aligned margin $m_p=y_pz_p$. Within each reported resolved set $\mathcal{R}$,
\begin{equation}
\mathrm{PairAcc}(\mathcal{R})=
\frac{1}{|\mathcal{R}|}\sum_{p\in\mathcal{R}}\mathbf{1}[m_p>0].
\label{eq:pairacc}
\end{equation}
Evaluator ties receive zero credit and remain in the denominator; unresolved references are excluded. Parsing failures are distinct from ties and do not constitute completed predictions. Thus, difficulty-conditioned accuracy describes the resolved subset, whose coverage may differ across regions.

\noindent\textbf{Directional discrimination.}
AUROC uses the A/B reference direction as its binary target and the unaligned margin $z_p$ as its decision score. For A-preferred and B-preferred subsets $\mathcal{R}^{+}$ and $\mathcal{R}^{-}$,
\begin{equation}
\mathrm{AUROC}=\frac{\#(z^{+}>z^{-})+\tfrac12\#(z^{+}=z^{-})}
{|\mathcal{R}^{+}|\,|\mathcal{R}^{-}|}.
\label{eq:auroc}
\end{equation}
PairAcc and AUROC are computed within each source and region. Cross-source comparisons concern repeated directions of performance differences.

\subsection{VisPrefDiag-Probe: Hard-Instance Diagnosis}
\noindent\textbf{Human judgment patterns.}
We describe recorded reasons and response confidence to distinguish reported difficulty situations, including visible differences without a clear preference, competing strengths, and comparable defects. Reasons for resolved choices and unresolved responses follow different question branches; their denominators and annotation units remain explicit. Response confidence concerns the annotator's own A/B/U answer, including confidence in an unresolved response. These descriptions do not identify population preference probabilities or establish causes of evaluator errors.

\noindent\textbf{Evaluator output margins.}
For numeric scores, the absolute output gap is
\begin{equation}
\Delta_{\mathcal{E}}(p)=|s_A-s_B|=|z_p|.
\label{eq:feature_gap}
\end{equation}
We examine score-plane and margin distributions alongside correctness. Small output gaps indicate weak score separation, not perceptual indistinguishability.

We retain the normalization conventions used by the existing result tables. For grouped ImageReward scores, normalize within each prompt group as $\tilde{s}_i=(s_i-\min_k s_k)/(\max_k s_k-\min_k s_k)$, assigning zero to zero-range groups. With $g_p=\tilde{s}_{p,+}-\tilde{s}_{p,-}$ oriented by the reference,
\begin{equation}
\mathrm{NormGap}=\left|\frac{1}{|\mathcal{R}|}\sum_{p\in\mathcal{R}}g_p\right|.
\label{eq:normgap}
\end{equation}
For the human-subset audit, each question is already a pair, so Table~\ref{tab:table2} instead uses $|\operatorname{mean}(m_p)|/\operatorname{SD}_{\mathrm{pop}}(z_p)$ within each split, with denominator one when its standard deviation is zero. The two normalizations are not numerically comparable. Neither is a standalone quality metric: taking an absolute mean discards its sign, and positive and negative margins can cancel. Distributional evidence is therefore needed to distinguish genuinely small gaps from cancellation.

\noindent\textbf{Held-out probability prediction.}
For the score-based evaluator examined probabilistically, map signed margins to A-preference probabilities using
\begin{equation}
p_{\mathcal{E}}(I_A\succ I_B\mid q)=\sigma(z_p/T_{\mathcal{E}}),
\label{eq:evaluator_probability}
\end{equation}
where $T_{\mathcal{E}}>0$ is fitted by log loss on calibration sessions and evaluated on disjoint held-out sessions. Brier score and log loss measure prediction quality against resolved reference labels; ten-bin ECE summarizes calibration discrepancy. Higher probability loss does not by itself imply greater calibration error. This analysis covers one evaluator on the human subset and estimates evaluator-side probabilities, not repeated-human preference distributions. Finally, matched-coverage comparisons examine how omitting Hard pairs changes retained-set accuracy, estimation precision, and ranking stability.

\section{Experiments}
\subsection{Benchmark Composition and Evaluation Setup}
\label{sec:Dataset_Construction}
\paragraph{Benchmark sources.}
We first analyze 6,399 ImageReward pairs by reference-rank separation, then examine explicit difficulty in two annotated source subsets (Table~\ref{tab:benchmark_composition}). PrefHardBench supplies 4,453 human-annotated questions; 2,082 resolve to A/B, with Hard/Mid/Easy coverage of 30.1\%/58.4\%/87.2\%. Framework defines reference resolution; Appendix~\ref{app:prefhard_data} documents the 4,773 original responses, confidence, reasons, and adjudication.

The Pick-a-Pic subset contains 1,500 comparisons across 454 prompts, sampled from disjoint random, PickScore-near-gap, and four-model consensus-near-gap pools. Consensus selection minimizes the maximum percentile of absolute PickScore, CLIPScore, VQAscore, and NIMA margins. GPT-5.5 annotates difficulty and reasons without selection scores or user choices; directional evaluation retains the existing user references. Machine preferences are stored separately. Random-pool confidence is unavailable and omitted from summaries. Human U and machine Tie are not pooled.

% Inline table: table_benchmark_composition (edit this block in the manuscript).
\begin{table}[tp]
\caption{Annotated benchmark composition. Human difficulty is manually assigned; Pick-a-Pic difficulty is GPT-5.5-assisted. Counts retain source-specific units; Pick-a-Pic sampling pools are disjoint.}
\label{tab:benchmark_composition}
\centering
\small
\setlength{\tabcolsep}{2.5pt}
\renewcommand{\arraystretch}{1.1}
\begin{tabular}{@{}llrrrr@{}}
\toprule
\makecell[l]{Source\\subset} & \makecell[l]{Sampling\\pool} & \makecell{Pair\\units} & Hard & Mid & Easy \\
\midrule
\makecell[l]{Human-\\annotated} & PrefHardBench & 4,453 & 2,682 & 933 & 838 \\
\midrule
Pick-a-Pic & Diverse random & 600 & 7 & 266 & 327 \\
 & \makecell[l]{PickScore\\near-gap} & 300 & 7 & 184 & 109 \\
 & \makecell[l]{Consensus\\near-gap} & 600 & 21 & 405 & 174 \\
 & Subset total & 1,500 & 35 & 855 & 610 \\
\bottomrule
\end{tabular}

\end{table}

\paragraph{Evaluation scope.}
Source-specific difficulty scales and interfaces remain distinct; cross-source results test descriptive replication. GPT-5.5 also evaluates two Pick-a-Pic configurations, which are identified separately. The ImageReward analysis uses 466 prompt groups and is not pooled with annotated-subset metrics.

Table~\ref{tab:table2} includes ten released traditional evaluator variants and five VLM backbones, each tested with Single-Score, Pairwise, and Evidence-First Reasoning. Pick-a-Pic uses four backbones and eleven completed Multi-Auction, Group-Rank, and Group-Budget configurations. These two-candidate interfaces aggregate valuations, rank A/B, or allocate a fixed budget. Swapped-image predictions are mapped back to image identity. Legacy groupwise interfaces retain their original scope. Model ties receive zero PairAcc credit; reference U is excluded, and parsing failures are distinct from ties.

\subsection{Main Results}
\label{sec:main-results}
% Inline table: table_imagereward_main (edit this block in the manuscript).
\begin{table}[tp]
\caption{ImageReward reference-rank analysis: PairAcc (\%) for all eight traditional evaluators and five unflagged Group-Rank backbones. Hard/Mid/Easy have 3,134/2,063/1,202 pairs. The flagged Llama Group-Rank configuration is omitted. Full protocol results are in Appendix~\ref{app:legacy_results}.}
\label{tab:table13}
\centering
\small
\setlength{\tabcolsep}{3pt}
\begin{tabular}{lrrrr}
\toprule
Evaluator & Overall & Hard & Mid & Easy \\
\midrule
CLIPScore & 56.79 & 53.57 & 59.09 & 61.23 \\
NIMA & 52.99 & 50.70 & 54.14 & 56.99 \\
HPSv2 & 66.06 & 60.56 & 68.06 & 76.96 \\
PickScore & 62.73 & 58.49 & 63.65 & 72.21 \\
ImageReward & 65.15 & 59.60 & 68.06 & 74.63 \\
Q-Align (IQA) & 54.60 & 52.58 & 55.31 & 58.65 \\
Q-Align (IAA) & 55.18 & 52.23 & 56.52 & 60.57 \\
VQAscore & 56.52 & 54.44 & 57.83 & 59.73 \\
\midrule
\multicolumn{5}{c}{VLM Group-Rank interfaces} \\
Qwen3VL-4B & 59.42 & 57.05 & 60.79 & 63.23 \\
Qwen3VL-8B & 62.88 & 58.17 & 65.63 & 70.47 \\
Qwen3VL-30B & 56.79 & 53.41 & 57.00 & 65.22 \\
Kimi-K2.5 & 70.65 & 65.79 & 73.39 & 78.62 \\
Gemini-3-Flash & 65.71 & 60.66 & 67.77 & 75.37 \\
\bottomrule
\end{tabular}
\end{table}

% Inline table: table2 (edit this block in the manuscript).
\begin{table*}[tp]
\centering
\caption{Human-subset results: PA = PairAcc (\%), NG = NormGap, AUC = AUROC (\%). All runs cover the full release; metrics use 2,082 resolved A/B questions (806/545/731 Hard/Mid/Easy). Model ties receive zero PA credit. NG uses split-level margin standardization (Section~\ref{sec:VisPrefDiag_Framework}) and is not comparable to ImageReward NG. Evidence-First denotes Evidence-First Reasoning. Three local Single-Score models use repaired prompts without a fixed zero-score example. Bold denotes the best PairAcc and AUROC values within each column.}
\label{tab:table2}
\small
\setlength{\tabcolsep}{2pt}
\renewcommand{\arraystretch}{1.0}
\begin{tabular}{llcccccccccccc}
\toprule
\multirow{2}{*}{\textbf{Model}} & \multirow{2}{*}{\textbf{Method}} & \multicolumn{3}{c}{\textbf{Overall} ($n=2082$)} & \multicolumn{3}{c}{\textbf{Hard} ($n=806$)} & \multicolumn{3}{c}{\textbf{Mid} ($n=545$)} & \multicolumn{3}{c}{\textbf{Easy} ($n=731$)} \\
\cmidrule(lr){3-5}\cmidrule(lr){6-8}\cmidrule(lr){9-11}\cmidrule(lr){12-14}
 & & \textbf{PA}$\uparrow$ & \textbf{NG} & \textbf{AUC}$\uparrow$ & \textbf{PA}$\uparrow$ & \textbf{NG} & \textbf{AUC}$\uparrow$ & \textbf{PA}$\uparrow$ & \textbf{NG} & \textbf{AUC}$\uparrow$ & \textbf{PA}$\uparrow$ & \textbf{NG} & \textbf{AUC}$\uparrow$ \\
\midrule
-- & \textit{Random baseline} & \textit{50.00} & \textit{0.000} & \textit{50.00} & \textit{50.00} & \textit{0.000} & \textit{50.00} & \textit{50.00} & \textit{0.000} & \textit{50.00} & \textit{50.00} & \textit{0.000} & \textit{50.00} \\
\midrule
\multicolumn{14}{c}{\textbf{Traditional Evaluators}} \\
\midrule
\multirow{10}{*}{Traditional} & CLIPScore & 48.27 & 0.043 & 47.81 & 50.99 & 0.012 & 51.48 & 48.62 & 0.015 & 49.45 & 45.01 & 0.113 & 42.72 \\
 & NIMA & 53.70 & 0.092 & 54.71 & 53.23 & 0.044 & 53.33 & 54.13 & 0.103 & 55.21 & 53.90 & 0.129 & 55.90 \\
 & HPSv2 & 58.98 & 0.217 & 62.14 & 58.19 & 0.162 & 59.42 & 57.80 & 0.171 & 59.91 & 60.74 & 0.299 & 66.41 \\
 & PickScore & 51.15 & 0.003 & 51.00 & 48.88 & 0.032 & 47.86 & 52.29 & 0.037 & 53.22 & 52.80 & 0.003 & 52.41 \\
 & ImageReward & 57.35 & 0.211 & 61.29 & 55.46 & 0.184 & 59.73 & 55.41 & 0.153 & 58.13 & 60.88 & 0.275 & 64.98 \\
 & Q-Align (IQA) & 53.65 & 0.095 & 54.41 & 54.22 & 0.079 & 54.28 & 50.64 & 0.026 & 50.31 & 55.27 & 0.156 & 57.46 \\
 & Q-Align (IAA) & 52.35 & 0.091 & 53.98 & 50.50 & 0.065 & 52.81 & 52.66 & 0.095 & 54.28 & 54.17 & 0.113 & 54.80 \\
 & VQAscore & 56.92 & 0.208 & 60.10 & 54.96 & 0.108 & 55.66 & 54.86 & 0.153 & 57.51 & 60.60 & 0.315 & 66.37 \\
 & RichHF & 54.03 & 0.086 & 55.25 & 52.61 & 0.084 & 54.70 & 53.76 & 0.069 & 54.28 & 55.81 & 0.101 & 55.99 \\
 & LLaVA-Reward & 49.18 & 0.012 & 49.51 & 49.38 & 0.009 & 49.07 & 46.97 & 0.066 & 46.99 & 50.62 & 0.026 & 51.71 \\
\midrule
\multicolumn{14}{c}{\textbf{LLM-as-a-Judge}} \\
\midrule
\multirow{3}{*}{Qwen3VL-4B} & Single-Score & 39.29 & 0.245 & 62.74 & 34.62 & 0.197 & 58.21 & 38.53 & 0.154 & 60.72 & 45.01 & 0.339 & 68.69 \\
 & Pairwise & 56.34 & 0.127 & 56.34 & 53.97 & 0.080 & 54.03 & 57.25 & 0.145 & 57.32 & 58.28 & 0.166 & 58.22 \\
 & Evidence-First & 54.85 & 0.139 & 56.81 & 52.73 & 0.093 & 54.63 & 55.23 & 0.154 & 58.16 & 56.91 & 0.179 & 58.40 \\
\multirow{3}{*}{Qwen3VL-8B} & Single-Score & 33.53 & 0.230 & 61.54 & 28.78 & 0.179 & 57.33 & 30.46 & 0.160 & 58.86 & 41.04 & 0.315 & 67.54 \\
 & Pairwise & 54.61 & 0.174 & 55.36 & 53.47 & 0.149 & 54.30 & 51.01 & 0.074 & 53.87 & 58.55 & 0.262 & 57.94 \\
 & Evidence-First & 55.28 & 0.141 & 56.80 & 52.98 & 0.091 & 54.54 & 52.11 & 0.085 & 54.80 & 60.19 & 0.235 & 60.83 \\
\multirow{3}{*}{Llama3.2V-11B} & Single-Score & 33.86 & 0.154 & 58.73 & 31.76 & 0.121 & 56.90 & 33.03 & 0.101 & 56.41 & 36.80 & 0.220 & 62.47 \\
 & Pairwise & 50.34 & 0.031 & 50.64 & 50.12 & 0.013 & 50.69 & 48.44 & 0.048 & 51.16 & 51.98 & 0.125 & 50.11 \\
 & Evidence-First & 49.95 & 0.002 & 50.00 & 49.13 & 0.056 & 49.49 & 48.81 & 0.085 & 51.38 & 51.71 & 0.117 & 49.55 \\
\multirow{3}{*}{GPT-6-Luna} & Single-Score & 57.44 & 0.232 & 64.70 & 55.09 & 0.184 & 61.04 & 57.80 & 0.205 & 64.61 & 59.78 & 0.296 & 68.42 \\
 & Pairwise & 64.75 & 0.295 & 64.75 & 61.04 & 0.221 & 61.02 & \textbf{67.89} & \textbf{0.359} & \textbf{67.73} & 66.48 & 0.330 & 66.52 \\
 & Evidence-First & \textbf{64.84} & \textbf{0.298} & \textbf{64.84} & \textbf{62.16} & \textbf{0.246} & \textbf{62.11} & 65.87 & 0.319 & 65.70 & \textbf{67.03} & 0.341 & 67.12 \\
\multirow{3}{*}{Qwen3.8-27B} & Single-Score & 53.60 & 0.280 & 64.68 & 49.13 & 0.168 & 58.97 & 56.15 & 0.258 & 65.68 & 56.63 & \textbf{0.391} & \textbf{69.76} \\
 & Pairwise & 61.10 & 0.263 & 63.34 & 57.32 & 0.186 & 59.51 & 59.27 & 0.230 & 61.74 & 66.62 & 0.372 & 68.58 \\
 & Evidence-First & 56.53 & 0.195 & 59.93 & 51.36 & 0.107 & 55.44 & 56.51 & 0.181 & 59.41 & 62.24 & 0.301 & 65.21 \\
\bottomrule
\end{tabular}

\end{table*}

Table~\ref{tab:table13} reveals heterogeneous performance across reference-rank strata. HPSv2 Hard/Easy PairAcc is 60.56/76.96, ImageReward 59.60/74.63, and Qwen3VL-8B Group-Rank 58.17/70.47. Other methods are flatter or non-monotonic. The gap is therefore a conditional pattern rather than a universal law; overall scores should be read alongside split-level results.

The human subset provides an explicit-difficulty view: all 15 complete VLM configurations have higher Easy than Hard PairAcc, while traditional evaluators show mixed directions. These estimates cover only resolved A/B references: 30.1\% of Hard questions versus 87.2\% of Easy. Thus, annotated difficulty and ImageReward rank separation retain distinct units and interpretations.

\noindent\textbf{Reference separation and annotated difficulty reveal different views.}
The source-specific results also expose exceptions that aggregate summaries can hide. CLIPScore increases from 53.57\% on Hard to 61.23\% on Easy under ImageReward rank separation, but decreases from 50.99\% to 45.01\% under human-subset difficulty labels. HPSv2 retains the Easy-over-Hard direction in both. These comparisons involve different content and references, so they do not identify an annotation effect. They show why a reference-rank gap and an explicit difficulty label cannot be treated as interchangeable measurements. The repeated VLM direction coexists with evaluator-specific exceptions, rather than establishing one universal difficulty law.

\noindent\textbf{Coverage changes the population being evaluated.}
A Hard accuracy estimate is not an estimate over every Hard question. In the human subset, only 806 of 2,682 Hard questions have resolved A/B references, compared with 731 of 838 Easy questions. The remaining comparisons are retained for coverage and annotation analysis, rather than silently treated as correct, incorrect, or tied model predictions. Consequently, higher accuracy on the resolved portion cannot establish reliability on unresolved comparisons. Reporting coverage and performance together makes this selection explicit: the difficulty gap describes evaluator discrimination conditional on an available reference, while the coverage gap describes the availability of that reference. Neither quantity substitutes for the other.

\noindent\textbf{Protocol gains do not eliminate the gap.}
Table~\ref{tab:table2} distinguishes strategy from difficulty effects. GPT-6-Luna Pairwise and Evidence-First achieve 64.75\% and 64.84\% overall, whereas Qwen3.8-27B Pairwise exceeds reasoning (61.10\% versus 56.53\%). Reasoning thus offers no universal advantage. Qwen3VL-4B Single-Score combines 39.29\% strict PairAcc with 62.74\% AUROC: model ties receive zero accuracy credit but half credit in AUROC, so below-chance strict accuracy alone does not establish reversed preferences.

\noindent\textbf{Backbone size does not replace conditional evaluation.}
Within the Qwen3VL family, Pairwise accuracy is 56.34\% for 4B and 54.61\% for 8B; their Hard accuracies are 53.97\% and 53.47\%. A larger backbone therefore does not guarantee improvement for this tested interface. Qwen3.8-27B and GPT-6-Luna achieve higher Hard Pairwise accuracy, 57.32\% and 61.04\%, but differ in training and model identity as well as scale. We consequently report backbone--protocol configurations separately instead of attributing their differences to parameter count. The diagnostic question is whether a configuration's improved overall performance extends to its difficult comparisons.

At matched 51.02\% coverage, omitting ImageReward Hard pairs raises mean PairAcc by 2.78 points versus $-0.07$ under random thinning. Yet the median prompt-cluster interval widens from 4.05 to 5.44 points, and ranking stability matches random thinning ($\tau=0.901$ for both). Higher retained accuracy therefore need not improve precision or stability. This legacy aggregate includes the flagged Llama configuration.

\subsection{Consistency Across Source Subsets}
\label{sec:cross_source_consistency}
The Easy-over-Hard direction repeats across all 15 human-subset VLM configurations (Table~\ref{tab:table2}) and all eleven Pick-a-Pic configurations (Table~\ref{tab:pick_source_results}). Excluding the two GPT-5.5 configurations sharing the difficulty annotator leaves nine of nine. Interfaces differ across sources, so this tests descriptive replication, not matched source effects or equal accuracies. Traditional evaluators remain mixed.

% Inline table: table_pick_source_results (edit this block in the manuscript).
\begin{table*}[tp]
\caption{Pick-a-Pic PairAcc and identity-corrected order-flip rates (\%). All configurations cover 1,500 comparisons (35 Hard, 855 Mid, 610 Easy). $\dagger$: GPT-5.5 also supplied difficulty labels. Source-specific interfaces differ from Table~\ref{tab:table2}; cross-source comparisons concern within-subset trend directions.}
\label{tab:pick_source_results}
\centering
\small
\setlength{\tabcolsep}{5pt}
\renewcommand{\arraystretch}{1.05}
\begin{tabular}{llrrrrr}
\toprule
Backbone & Interface & Overall & Hard & Mid & Easy & Order flip \\
\midrule
GPT-5.5$^{\dagger}$ & Multi-Auction & 63.53 & 54.29 & 57.66 & 72.30 & 16.22 \\
GPT-5.5$^{\dagger}$ & Group-Budget & 64.27 & 60.00 & 58.36 & 72.79 & 11.80 \\
Claude Sonnet 4.5 & Multi-Auction & 58.80 & 60.00 & 54.62 & 64.59 & 29.88 \\
Claude Sonnet 4.5 & Group-Rank & 59.13 & 57.14 & 54.85 & 65.25 & 34.53 \\
Claude Sonnet 4.5 & Group-Budget & 57.33 & 54.29 & 52.16 & 64.75 & 39.28 \\
Qwen3VL-8B & Multi-Auction & 51.93 & 51.43 & 46.90 & 59.02 & 55.93 \\
Qwen3VL-8B & Group-Rank & 50.73 & 51.43 & 47.72 & 54.92 & 85.81 \\
Qwen3VL-8B & Group-Budget & 56.27 & 57.14 & 50.99 & 63.61 & 62.78 \\
Qwen3VL-4B & Multi-Auction & 55.87 & 51.43 & 51.93 & 61.64 & 39.85 \\
Qwen3VL-4B & Group-Rank & 55.73 & 54.29 & 52.05 & 60.98 & 60.67 \\
Qwen3VL-4B & Group-Budget & 54.47 & 48.57 & 52.63 & 57.38 & 63.64 \\
\bottomrule
\end{tabular}

\end{table*}

The Pick-a-Pic subset contains only 35 Hard examples. It also shows high order-flip rates for several local-model interfaces, reaching 85.81\% for Qwen3VL-8B Group-Rank. Positive Easy--Hard differences therefore coexist with substantial interface sensitivity. Neither the small Hard group nor these heterogeneous protocols supports a claim of universal or statistically established cross-source invariance.

\paragraph{Difficulty distribution and recorded reasons.}
The Mid+Hard share in the Pick-a-Pic pools is 45.5\% under diverse random sampling, 63.7\% under PickScore near-gap selection, and 71.0\% under consensus near-gap selection. The strict Hard counts are 7, 7, and 21, respectively. These are enrichment statistics under machine labels, not validation of an intrinsic difficulty scale. Both source subsets already contain reasons: the human subset records alignment, quality, style, ambiguity and trade-offs, while the machine annotation records related visual categories. The Pick-a-Pic labels include 674 clear-alignment cases and 553 alignment--quality trade-offs. These categories describe the comparison context across all difficulty levels; they are not all explanations of Hard cases. We retain the original taxonomies and do not pool their frequencies or confidence scales.

\begin{figure*}[t]
\centering
\includegraphics[width=\textwidth,keepaspectratio]{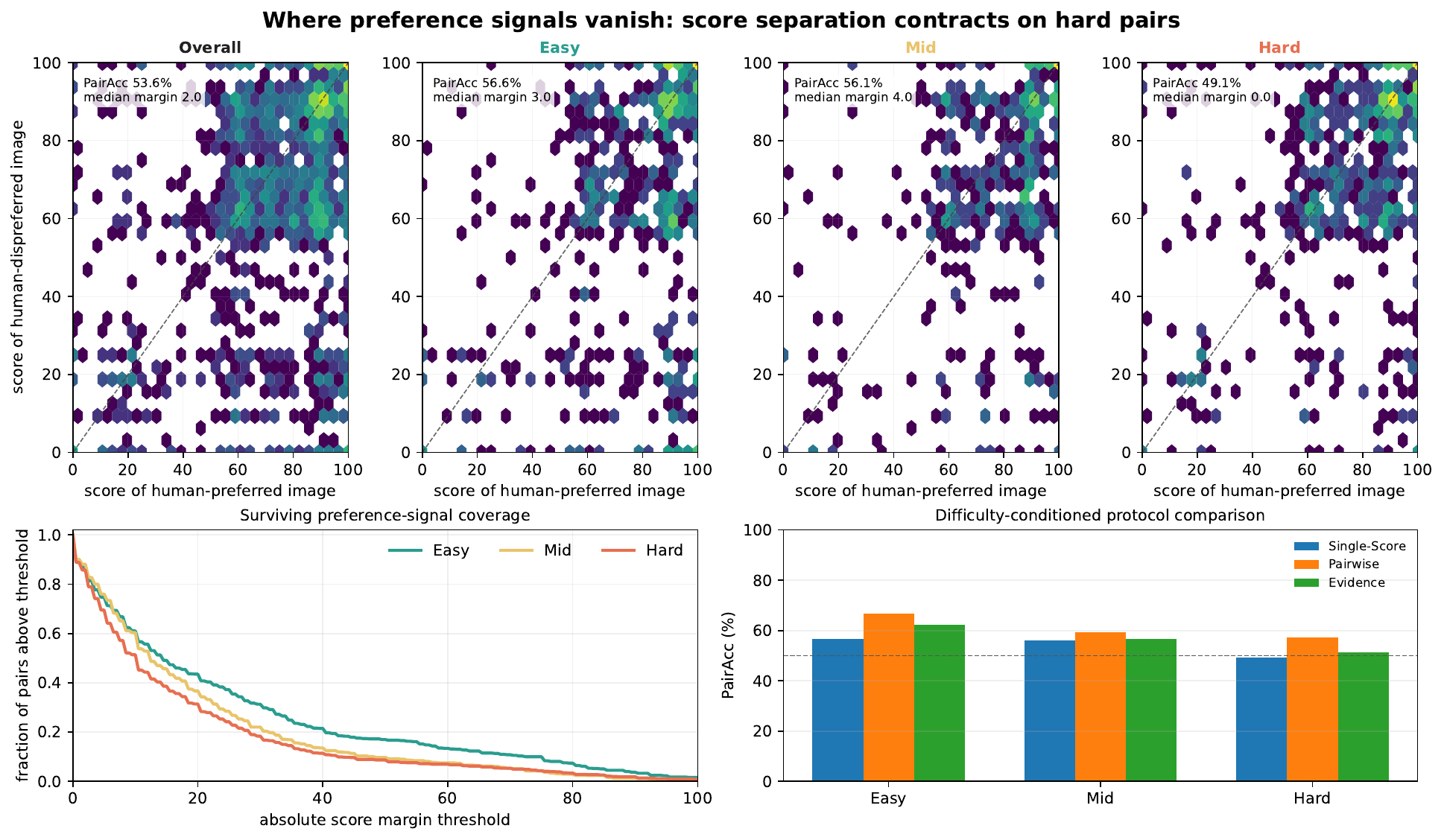}
\caption{\textbf{Signal-vanishing diagnostic on the refreshed release.} Top: score planes for Qwen3.8-27B Single-Score, oriented by the benchmark preference; the dashed diagonal marks zero evaluator margin. Bottom left: surviving fraction of absolute margins above a threshold. Bottom right: PairAcc by difficulty for the three available protocols. Directional metrics exclude unresolved U labels.}
\Description{Preferred-versus-dispreferred score planes, margin-threshold curves, and protocol accuracies for Qwen3.8-27B on the human-annotated subset.}
\label{fig:signal_vanishing}
\end{figure*}

\subsection{Probability Prediction on Held-Out Sessions}
\label{sec:probability_diagnostic}
We fit Eq.~\ref{eq:evaluator_probability} to Qwen3.8-27B Single-Score outputs on 2,082 resolved human-subset references. Deterministic session hashing assigns 323 sessions (1,612 pairs) to calibration and 92 (470 pairs) to testing. Sessions are disjoint, although prompts or images may overlap; implementation details appear in Appendix~\ref{app:probability_details}.

Temperature $T=51.623$ yields held-out Brier 0.2226 (95\% session-cluster interval [0.2138, 0.2316]), log loss 0.6336 ([0.6141, 0.6536]), and ECE-10 0.0299.

% Inline table: table_probability_main (edit this block in the manuscript).
\begin{table}[tp]
\caption{Session-held-out probability diagnostics for Qwen3.8-27B Single-Score on resolved human-subset A/B references. Brier and log loss assess prediction quality; ECE assesses calibration discrepancy.}
\label{tab:probability_main}
\centering
\small
\setlength{\tabcolsep}{4pt}
\begin{tabular}{lrrrr}
\toprule
Region & $n$ & Brier & Log loss & ECE-10 \\
\midrule
Overall & 470 & 0.2226 & 0.6336 & 0.0299 \\
Hard & 172 & 0.2395 & 0.6724 & 0.0345 \\
Mid & 127 & 0.2295 & 0.6491 & 0.1422 \\
Easy & 171 & 0.2005 & 0.5832 & 0.1444 \\
\bottomrule
\end{tabular}

\end{table}

Table~\ref{tab:probability_main} shows higher Brier score and log loss on Hard than Easy, while ECE is non-monotonic. Brier and log loss describe probability prediction quality; their difficulty trend alone does not imply that calibration error increases monotonically. ECE is a bin-sensitive point estimate at these subgroup sizes. All results condition on resolved A/B references, whose coverage differs by difficulty. They calibrate an evaluator against a selected benchmark direction rather than estimating a repeated-human preference distribution.

Five-fold session-grouped cross-validation provides a complementary check beyond the fixed holdout. Its out-of-fold Brier score is 0.2306 versus 0.2503 for the training-fold prevalence baseline; log loss is 0.6516 versus 0.6938. Session-cluster intervals for both paired loss differences exclude zero (Appendix~\ref{app:probability_details}). Thus, the probability mapping retains predictive information overall, even though prediction quality varies across difficulty regions. This does not establish cross-source calibration or eliminate possible prompt/image overlap.

\noindent\textbf{Probability quality is not synonymous with calibration.}
The Hard--Easy Brier difference in Table~\ref{tab:probability_main} is 0.0390, and the log-loss difference is 0.0892. These losses assess the complete probability prediction, whereas ECE measures a binned discrepancy between confidence and outcomes. A predictor close to 0.5 can have low calibration error yet provide little discrimination. Conversely, informative predictions can still require calibration. The lower Hard ECE therefore does not overturn its higher prediction losses, nor does it establish superior judging ability. These subgroup point estimates characterize the examined evaluator on resolved references; they do not establish statistical significance or a universal pattern across models.

\subsection{Analysis of Hard Instances}
\label{sec:hard_analysis}
\noindent\textbf{Human uncertainty has a recorded structure.}
Of 4,773 raw human responses, 2,511 are U, with mean confidence 4.02 versus 3.74 for A/B. Respondents can thus report confidence in an unresolved answer. U reasons include visible differences without a clear winner (39.3\%), comparable defects (37.6\%), and competing strengths (16.4\%); almost no visible difference accounts for 2.7\%. The first three categories overlap and jointly cover 89.2\%. These summaries include repeats and all difficulties, not only Hard questions (Appendix~\ref{app:prefhard_data}). They distinguish reported judgment situations without establishing what evaluators perceived or why they failed.

An alternative ImageReward partition uses the overall-rating gap across all valid pairs. Mean PairAcc over eight traditional evaluators is 55.11\% for 2,799 equal-rating pairs and 78.19\% for 200 pairs with gaps of at least three points. Equal overall ratings therefore coexist with directional reference rankings and some usable discrimination. This association does not identify its cause. Counts and definitions are in Appendix~\ref{app:partition_details}.

Figure~\ref{fig:signal_vanishing} examines Qwen3.8-27B on the refreshed human subset. Near-diagonal scores indicate weak output margins; above-diagonal points are errors. Hard has median aligned margin 0.0 and PairAcc 49.1\%, versus 3.0 and 56.6\% on Easy. Margin-threshold curves and three-protocol accuracies provide complementary views. These are observational diagnostics, reported separately from the ImageReward rank-gap study.

\noindent\textbf{Reading the margin evidence.}
A small absolute mean aligned margin may reflect cancellation of large correct and incorrect margins. Near-diagonal concentration instead shows small differences directly. Distributional evidence therefore complements NormGap, while remaining an output-level association that cannot isolate perception, calibration, elicitation, or preference ambiguity as the cause.

\subsection{Interface Sensitivity}
Five prompt rephrasings and five image-order shuffles vary one interface factor at a time on ImageReward. HPSv2 Hard/Easy PairAcc remains 60.01/75.71 under rephrasing versus 60.56/76.96 by default. This persistence does not establish invariance; Pick-a-Pic order-flip rates separately expose interface sensitivity (Table~\ref{tab:pick_source_results}).

\noindent\textbf{Partition sensitivity.}
\label{sec:partition_sensitivity}
Across the same eight traditional evaluators, mean Easy--Hard AUROC differences range from 2.19 points under the group-rank rule to 12.94 under the pair-rank rule. The alternatives assign different groups and, for score-based rules, depend on the evaluator. This is sensitivity to an operational partition, rather than independent validation of human difficulty; Appendix~\ref{app:partition_details} reports the definitions and compact results.

\section{Conclusion and Future Work}
VisPrefDiag diagnoses decisions, reference coverage, and probability predictions across difficulty regions. Reference-rank analysis and both annotated sources reveal conditional performance differences. All complete VLM configurations have higher Easy than Hard accuracy within each annotated source, while traditional evaluators are mixed. One evaluator has higher Hard Brier and log loss, but non-monotonic ECE. These findings support conditional reporting rather than a single failure explanation. Repeated blinded judgments and matched interfaces remain necessary extensions.
\section*{Limitations}
Rank separation and annotated difficulty are distinct coordinates; source-specific difficulty labels are not a shared calibrated scale. Directional and probability metrics condition on uneven A/B coverage. Most human units have one judgment, and adjudicated repeats do not identify independent vote distributions. Pick-a-Pic difficulty is machine-assisted, contains only 35 Hard items, and shares its annotator with two evaluated configurations. Interfaces differ across sources; probability results cover one evaluator and the human subset only. Sessions can share prompts or images. Observational margin patterns do not isolate visual capacity, calibration, prompt sensitivity, or label ambiguity as the cause of errors.

\section*{Ethics Statement}
Preferences reflect individual and cultural context. We retain unresolved responses and provenance without treating single choices or machine confidence as human consensus. Applications should consider coverage and interface sensitivity.
\clearpage

\bibliographystyle{ACM-Reference-Format}
\bibliography{custom.bib}

@misc{xu2023imagerewardlearningevaluatinghuman,
      title={ImageReward: Learning and Evaluating Human Preferences for Text-to-Image Generation}, 
      author={Jiazheng Xu and Xiao Liu and Yuchen Wu and Yuxuan Tong and Qinkai Li and Ming Ding and Jie Tang and Yuxiao Dong},
      year={2023},
      eprint={2304.05977},
      archivePrefix={arXiv},
      primaryClass={cs.CV},
      url={https://arxiv.org/abs/2304.05977}, 
}

@inproceedings{sun2025bidding,
  title={Bidding for Influence: Auction-Driven Diffusion Image Generation},
  author={Sun, Lillian and Huang, Henry and Zhu, Fucheng Warren and Daras, Giannis and Daskalakis, Constantinos Costis},
  booktitle={ICML 2025 Workshop on Reliable and Responsible Foundation Models}
}

@article{shim2024bid,
  title={The Bid Picture: Auction-Inspired Multi-player Generative Adversarial Networks Training},
  author={Shim, Joo Yong and Choe, Jean Seong Bjorn and Kim, Jong-Kook},
  journal={arXiv preprint arXiv:2403.13866},
  year={2024}
}

@article{lee2024social,
  title={Social signals predict contemporary art prices better than visual features, particularly in emerging markets},
  author={Lee, Kangsan and Park, Jaehyuk and Goree, Sam and Crandall, David and Ahn, Yong-Yeol},
  journal={Scientific reports},
  volume={14},
  number={1},
  pages={11615},
  year={2024},
  publisher={Nature Publishing Group UK London}
}

@article{ma2022colors,
  title={Colors, emotions, and the auction value of paintings},
  author={Ma, Marshall Xiaoyin and Noussair, Charles N and Renneboog, Luc},
  journal={European Economic Review},
  volume={142},
  pages={104004},
  year={2022},
  publisher={Elsevier}
}

@inproceedings{hessel2021clipscore,
  title={Clipscore: A reference-free evaluation metric for image captioning},
  author={Hessel, Jack and Holtzman, Ari and Forbes, Maxwell and Le Bras, Ronan and Choi, Yejin},
  booktitle={Proceedings of the 2021 conference on empirical methods in natural language processing},
  pages={7514--7528},
  year={2021}
}

@inproceedings{ba2025enhancing,
  title={Enhancing reward models for high-quality image generation: Beyond text-image alignment},
  author={Ba, Ying and Zhang, Tianyu and Bai, Yalong and Mo, Wenyi and Liang, Tao and Su, Bing and Wen, Ji-Rong},
  booktitle={Proceedings of the IEEE/CVF International Conference on Computer Vision},
  pages={19022--19031},
  year={2025}
}

@inproceedings{liang2024rich,
  title={Rich human feedback for text-to-image generation},
  author={Liang, Youwei and He, Junfeng and Li, Gang and Li, Peizhao and Klimovskiy, Arseniy and Carolan, Nicholas and Sun, Jiao and Pont-Tuset, Jordi and Young, Sarah and Yang, Feng and others},
  booktitle={Proceedings of the IEEE/CVF Conference on Computer Vision and Pattern Recognition},
  pages={19401--19411},
  year={2024}
}

@article{qiu2025sentence,
  title={Sentence-level Reward Model can Generalize Better for Aligning LLM from Human Preference},
  author={Qiu, Wenjie and Li, Yi-Chen and Zhang, Xuqin and Zhang, Tianyi and Zhang, Yihang and Zhang, Zongzhang and Yu, Yang},
  journal={arXiv preprint arXiv:2503.04793},
  year={2025}
}

@inproceedings{talebi2018learned,
  title={Learned perceptual image enhancement},
  author={Talebi, Hossein and Milanfar, Peyman},
  booktitle={2018 IEEE international conference on computational photography (ICCP)},
  pages={1--13},
  year={2018},
  organization={IEEE}
}

@article{li2024aligning,
  title={Aligning diffusion models by optimizing human utility},
  author={Li, Shufan and Kallidromitis, Konstantinos and Gokul, Akash and Kato, Yusuke and Kozuka, Kazuki},
  journal={Advances in Neural Information Processing Systems},
  volume={37},
  pages={24897--24925},
  year={2024}
}

@article{kirstain2023pick,
  title={Pick-a-pic: An open dataset of user preferences for text-to-image generation},
  author={Kirstain, Yuval and Polyak, Adam and Singer, Uriel and Matiana, Shahbuland and Penna, Joe and Levy, Omer},
  journal={Advances in neural information processing systems},
  volume={36},
  pages={36652--36663},
  year={2023}
}

@inproceedings{wu2024towards,
  title={Towards open-ended visual quality comparison},
  author={Wu, Haoning and Zhu, Hanwei and Zhang, Zicheng and Zhang, Erli and Chen, Chaofeng and Liao, Liang and Li, Chunyi and Wang, Annan and Sun, Wenxiu and Yan, Qiong and others},
  booktitle={European Conference on Computer Vision},
  pages={360--377},
  year={2024},
  organization={Springer}
}

@inproceedings{li2023blip,
  title={Blip-2: Bootstrapping language-image pre-training with frozen image encoders and large language models},
  author={Li, Junnan and Li, Dongxu and Savarese, Silvio and Hoi, Steven},
  booktitle={International conference on machine learning},
  pages={19730--19742},
  year={2023},
  organization={PMLR}
}

@article{yarom2023you,
  title={What you see is what you read? improving text-image alignment evaluation},
  author={Yarom, Michal and Bitton, Yonatan and Changpinyo, Soravit and Aharoni, Roee and Herzig, Jonathan and Lang, Oran and Ofek, Eran and Szpektor, Idan},
  journal={Advances in Neural Information Processing Systems},
  volume={36},
  pages={1601--1619},
  year={2023}
}

@inproceedings{tu2025automatic,
  title={Automatic evaluation for text-to-image generation: Task-decomposed framework, distilled training, and meta-evaluation benchmark},
  author={Tu, Rong-Cheng and Ma, Zi-Ao and Lan, Tian and Zhao, Yuehao and Huang, He-Yan and Mao, Xian-Ling},
  booktitle={Proceedings of the 63rd Annual Meeting of the Association for Computational Linguistics (Volume 1: Long Papers)},
  pages={22340--22361},
  year={2025}
}

@inproceedings{liu2025truth,
  title={The truth becomes clearer through debate! multi-agent systems with large language models unmask fake news},
  author={Liu, Yuhan and Liu, Yuxuan and Zhang, Xiaoqing and Chen, Xiuying and Yan, Rui},
  booktitle={Proceedings of the 48th International ACM SIGIR Conference on Research and Development in Information Retrieval},
  pages={504--514},
  year={2025}

}

@inproceedings{goree2021does,
  title={What Does it Take to Cross the Aesthetic Gap? The Development of Image Aesthetic Quality Assessment in Computer Vision.},
  author={Goree, Samuel},
  booktitle={ICCC},
  pages={11--15},
  year={2021}
}

@article{gao2025sa,
  title={SA-IQA: Redefining Image Quality Assessment for Spatial Aesthetics with Multi-Dimensional Rewards},
  author={Gao, Yuan and Song, Jin},
  journal={arXiv preprint arXiv:2512.05098},
  year={2025}
}

@article{wu2024multimodal,
  title={Multimodal large language model is a human-aligned annotator for text-to-image generation},
  author={Wu, Xun and Huang, Shaohan and Wei, Furu},
  journal={arXiv preprint arXiv:2404.15100},
  year={2024}
}

@inproceedings{du2023improving,
  title={Improving factuality and reasoning in language models through multiagent debate},
  author={Du, Yilun and Li, Shuang and Torralba, Antonio and Tenenbaum, Joshua B and Mordatch, Igor},
  booktitle={Forty-first International Conference on Machine Learning},
  year={2023}
}

@article{shinn2023reflexion,
  title={Reflexion: Language agents with verbal reinforcement learning},
  author={Shinn, Noah and Cassano, Federico and Gopinath, Ashwin and Narasimhan, Karthik and Yao, Shunyu},
  journal={Advances in Neural Information Processing Systems},
  volume={36},
  pages={8634--8652},
  year={2023}
}

@article{li2026grading,
  title={Grading Scale Impact on LLM-as-a-Judge: Human-LLM Alignment Is Highest on 0-5 Grading Scale},
  author={Li, Weiyue and Zhao, Minda and Dong, Weixuan and Cai, Jiahui and Wei, Yuze and Pocress, Michael and Li, Yi and Yuan, Wanyan and Wang, Xiaoyue and Hou, Ruoyu and others},
  journal={arXiv preprint arXiv:2601.03444},
  year={2026}
}

@inproceedings{yao2022react,
  title={React: Synergizing reasoning and acting in language models},
  author={Yao, Shunyu and Zhao, Jeffrey and Yu, Dian and Du, Nan and Shafran, Izhak and Narasimhan, Karthik R and Cao, Yuan},
  booktitle={The eleventh international conference on learning representations},
  year={2022}
}

@article{cheruiyot2025survey,
  title={A survey of multi agent reinforcement learning: Federated learning and cooperative and noncooperative decentralized regimes},
  author={Cheruiyot, Kemboi and Kiprotich, Nickson and Kungurtsev, Vyacheslav and Mugo, Kennedy and Mwirigi, Vivian and Ngesa, Marvin},
  journal={arXiv preprint arXiv:2507.06278},
  year={2025}
}

@article{abou2025agentic,
  title={Agentic AI: a comprehensive survey of architectures, applications, and future directions},
  author={Abou Ali, Mohamad and Dornaika, Fadi and Charafeddine, Jinan},
  journal={Artificial Intelligence Review},
  volume={59},
  number={1},
  pages={11},
  year={2025},
  publisher={Springer}
}

@article{hall2024evalgim,
  title={Evalgim: A library for evaluating generative image models},
  author={Hall, Melissa and Ma{\~n}as, Oscar and Askari-Hemmat, Reyhane and Ibrahim, Mark and Ross, Candace and Astolfi, Pietro and Ifriqi, Tariq Berrada and Havasi, Marton and Benchetrit, Yohann and Ullrich, Karen and others},
  journal={arXiv preprint arXiv:2412.10604},
  year={2024}
}

@inproceedings{otani2023toward,
  title={Toward verifiable and reproducible human evaluation for text-to-image generation},
  author={Otani, Mayu and Togashi, Riku and Sawai, Yu and Ishigami, Ryosuke and Nakashima, Yuta and Rahtu, Esa and Heikkil{\"a}, Janne and Satoh, Shin’ichi},
  booktitle={Proceedings of the IEEE/CVF Conference on Computer Vision and Pattern Recognition},
  pages={14277--14286},
  year={2023}
}

@article{iigaya2021aesthetic,
  title={Aesthetic preference for art can be predicted from a mixture of low-and high-level visual features},
  author={Iigaya, Kiyohito and Yi, Sanghyun and Wahle, Iman A and Tanwisuth, Koranis and O’Doherty, John P},
  journal={Nature Human Behaviour},
  volume={5},
  number={6},
  pages={743--755},
  year={2021},
  publisher={Nature Publishing Group UK London}
}

@article{parraga2025aesthetics,
  title={Aesthetics Without Semantics},
  author={Parraga, C Alejandro and Mu{\~n}oz Gonzalez, Marcos and Penacchio, Olivier and Raducanu, Bogdan and Otazu, Xavier},
  journal={Available at SSRN 4817083},
  year={2025}
}

@article{wu2023human,
  title={Human preference score v2: A solid benchmark for evaluating human preferences of text-to-image synthesis},
  author={Wu, Xiaoshi and Hao, Yiming and Sun, Keqiang and Chen, Yixiong and Zhu, Feng and Zhao, Rui and Li, Hongsheng},
  journal={arXiv preprint arXiv:2306.09341},
  year={2023}
}

@article{wu2023q,
  title={Q-align: Teaching lmms for visual scoring via discrete text-defined levels},
  author={Wu, Haoning and Zhang, Zicheng and Zhang, Weixia and Chen, Chaofeng and Liao, Liang and Li, Chunyi and Gao, Yixuan and Wang, Annan and Zhang, Erli and Sun, Wenxiu and others},
  journal={arXiv preprint arXiv:2312.17090},
  year={2023}
}

@inproceedings{lin2024evaluating,
  title={Evaluating text-to-visual generation with image-to-text generation},
  author={Lin, Zhiqiu and Pathak, Deepak and Li, Baiqi and Li, Jiayao and Xia, Xide and Neubig, Graham and Zhang, Pengchuan and Ramanan, Deva},
  booktitle={European Conference on Computer Vision},
  pages={366--384},
  year={2024},
  organization={Springer}
}

@misc{ji2026marketimage,
  title        = {Do Transaction Prices Reflect Visual Preference? A Diagnostic Study with Multimodal Language Models},
  author       = {Fengxian Ji and Jingpu Yang and Fan Zhang and Junhong Liang and Qian Jiang and Yuke Li and Jinri Guo and Rongxin Zhu and Zhuohan Xie},
  year         = {2026},
  eprint       = {2610.41358},
  archivePrefix = {arXiv},
  primaryClass = {cs.AI},
  url          = {https://arxiv.org/abs/2610.41358}
}

@inproceedings{ji-etal-2026-servimage,
  title     = {{S}erv{I}mage: An Image Generation and Editing Benchmark from Real-world Commercial Imaging Services},
  author    = {Ji, Fengxian and Yang, Jingpu and Song, Zirui and Gao, Lang and Liang, Junhong and Chen, Zhenhao and Zhang, Jinghui and Chen, Xiuying},
  booktitle = {Proceedings of the 64th Annual Meeting of the {A}ssociation for {C}omputational {L}inguistics (Volume 1: Long Papers)},
  year      = {2026},
  pages     = {43504--43529},
  publisher = {Association for Computational Linguistics},
  doi       = {10.18653/v1/2026.acl-long.2014},
  url       = {https://aclanthology.org/2026.acl-long.2014/}
}

@misc{cui2026textalign,
  title        = {{TextAlign}: Preference Alignment for Text Rendering with Hierarchical Rewards},
  author       = {Mingxuan Cui and Jingpu Yang and Fengxian Ji and Qian Jiang and Zhecheng Shi and Jiaming Wang and Zirui Song and Zhuohan Xie and Fajri Koto and Xiuying Chen},
  year         = {2026},
  eprint       = {2605.19320},
  archivePrefix = {arXiv},
  primaryClass = {cs.CV},
  url          = {https://arxiv.org/abs/2605.19320}
}

@misc{ji2026stylewins,
  title        = {Style Wins, Substance Loses: A Diagnosis of {LLM}-as-Judge in Idea Generation},
  author       = {Fengxian Ji and Yuke Li and Jingpu Yang and Juanfan Wu and Fan Zhang and Zhexuan Cui and Yu Xie and Min Peng and Qianqian Xie and Xiuying Chen and Zhuohan Xie},
  year         = {2026},
  eprint       = {2608.01666},
  archivePrefix = {arXiv},
  primaryClass = {cs.CL},
  url          = {https://arxiv.org/abs/2608.01666}
}

@inproceedings{li2026m3madbench,
  title     = {{M3MAD-Bench}: Multi-Dimensional Evaluation of Multi-Agent Debate Across Domains and Modalities},
  author    = {Ao Li and Jinghui Zhang and Luyu Li and Yuxiang Duan and Lang Gao and Mingcai Chen and Weijun Qin and Shaopeng Li and Fengxian Ji and Ning Liu and Lizhen Cui and Xiuying Chen and Yuntao Du},
  booktitle = {Proceedings of the 34th ACM International Conference on Multimedia},
  year      = {2026},
  pages     = {4308--4317},
  publisher = {Association for Computing Machinery},
  doi       = {10.1145/3767308.3835372},
  url       = {https://doi.org/10.1145/3767308.3835372}
}

@inproceedings{zhang-etal-2026-revico,
  title     = {{R}e{V}i{C}o: Unveiling the Limitations of {VLM}s in Visual Text Understanding via Error Correction},
  author    = {Zhang, Bojun and Liang, Junhong and Zhai, Feifei and Ji, Fengxian and Zhou, Yu},
  booktitle = {Proceedings of the 2026 Conference on Empirical Methods in Natural Language Processing},
  year      = {2026},
  pages     = {19606--19622},
  publisher = {Association for Computational Linguistics},
  doi       = {10.18653/2026.emnlp-main.845},
  url       = {https://aclanthology.org/2026.emnlp-main.845/}
}

@inproceedings{ji-etal-2026-finestate,
  title     = {{F}ine{S}tate-Bench: Benchmarking State-Conditioned Grounding for Fine-grained {GUI} State Setting},
  author    = {Ji, Fengxian and Yang, Jingpu and Song, Zirui and Wang, Yuanxi and Cui, Zhexuan and Li, Yuke and Jiang, Qian and Chen, Xiuying},
  booktitle = {Findings of the {A}ssociation for {C}omputational {L}inguistics: {ACL} 2026},
  year      = {2026},
  pages     = {43073--43088},
  publisher = {Association for Computational Linguistics},
  doi       = {10.18653/v1/2026.findings-acl.2136},
  url       = {https://aclanthology.org/2026.findings-acl.2136/}
}
\clearpage
\appendix
\section{PrefHardBench Data Details}
\label{app:prefhard_data}
\noindent\textbf{Release and analysis units.}
The human source subset is distributed as \texttt{data\_annotations.csv} and a directory of WebP images. The CSV contains 4,773 judgment records, 4,453 question units, and 426 questionnaire sessions. The referenced content comprises 457 distinct English prompt strings and 2,668 distinct image filenames. A record is one response; a question unit is one prompt--image-pair comparison. Sessions are questionnaire identifiers, not a verified count of distinct people. There are 4,144 single-response units, 298 with two responses, and 11 with three. Repeated records are retained for annotation analysis but do not increase the denominator of question-level evaluator metrics.

\noindent\textbf{Stored fields and task.}
The current CSV has 15 fields: session and question identifiers; questionnaire position; English and Chinese prompts; left and right image filenames; the A/B/U judgment; chosen and rejected filenames; response confidence; a reason code and optional free text; and unit-level difficulty and adjudicated answer fields. A denotes the left image, B the right, and U an unresolved preference. Confidence is an integer from 1 to 5 answering how certain respondents are that their preceding answer is correct; confidence in U therefore concerns an unresolved answer. The supplied three-way difficulty field is distinct from response confidence.

\noindent\textbf{Raw responses and resolved references.}
Raw judgments comprise 1,133 A, 1,129 B, and 2,511 U records. The \texttt{final\_answer} field supplies a unit-level adjudication for all 309 repeated units: 69 A, 57 B, and 183 U; it is empty for single-response units. For each question, evaluation uses its first CSV row, taking \texttt{final\_answer} when it is A/B/U and otherwise \texttt{judge}. This fixed rule yields 1,041 A, 1,041 B, and 2,371 U question references. Thus, the 2,262 raw A/B responses and 2,082 resolved A/B questions describe different units. Adjudication is not a new independent vote or evidence of unanimous original judgments.

\begin{table}[!ht]
\centering
\caption{Question-level difficulty and reference resolution in PrefHardBench. Coverage is the A/B count divided by all questions in the corresponding row.}
\label{tab:prefhard_reference_details}
\small
\setlength{\tabcolsep}{4pt}
\begin{tabular}{@{}lrrrr@{}}
\toprule
Difficulty & Questions & A/B & U & Coverage \\
\midrule
Hard & 2,682 & 806 & 1,876 & 30.1\% \\
Mid & 933 & 545 & 388 & 58.4\% \\
Easy & 838 & 731 & 107 & 87.2\% \\
Overall & 4,453 & 2,082 & 2,371 & 46.8\% \\
\bottomrule
\end{tabular}
\end{table}

\noindent\textbf{Difficulty and reference coverage.}
Human-assigned Hard, Mid, and Easy labels cover all question units and agree across repeated rows. Table~\ref{tab:prefhard_reference_details} retains U questions when calculating coverage but excludes them from directional and probability metrics. Difficulty and preference are associated annotations, so their relationship is descriptive, not independent validation of the difficulty split. These labels are not reference-rank gaps or repeated-vote disagreement estimates.

\noindent\textbf{Confidence and reasons.}
Across raw records, A/B responses have mean confidence 3.74, with 69.7\% scoring 4--5; U responses have mean 4.02, with 76.8\% scoring 4--5. These are response-level summaries, not independent question-level estimates. U reasons allow multiple selections; A/B reasons are single-choice. The seven A/B categories cover alignment, visual quality, composition/style, a resolved cross-dimensional trade-off, defects on the rejected side, a slight overall preference, and an unspecified first impression.

\begin{table}[!ht]
\centering
\caption{Reasons selected in the 2,511 raw U records. Multiple selections are permitted, so percentages need not sum to 100.}
\label{tab:prefhard_unresolved_reasons}
\small
\setlength{\tabcolsep}{3pt}
\begin{tabular}{@{}lp{0.55\columnwidth}rr@{}}
\toprule
Code & Reported reason & Count & \% \\
\midrule
a1 & Almost no visible difference & 68 & 2.7 \\
a2 & Visible differences, no clear winner & 987 & 39.3 \\
a3 & Competing strengths, hard to weigh & 412 & 16.4 \\
a4 & Ambiguous prompt & 177 & 7.0 \\
a5 & Personal aesthetic taste & 114 & 4.5 \\
a6 & Comparable defects on both sides & 944 & 37.6 \\
a7 & Unspecified difficulty & 2 & 0.1 \\
\bottomrule
\end{tabular}
\end{table}

The union of a2/a3/a6 covers 2,241 U records (89.2\%); this is not the sum of their overlapping counts or the fraction of Hard questions. These reports describe perceived judgment difficulties, not verified causes of model errors.

\noindent\textbf{Data checks and limits.}
All referenced image files are present. Chosen/rejected fields are empty exactly for U responses, and optional reason text is empty throughout. Two records have a reason code from the opposite response branch: one U with b2 and one A/B with a1. The raw records are retained; Table~\ref{tab:prefhard_unresolved_reasons} lists the seven intended U categories. Exported data omit response times and completion timestamps, so timing-based quality checks cannot be reconstructed. Most units have one response, limiting population disagreement and preference-probability estimation. The accompanying web annotation tool supports additional collection, but its prospective protocol is not evidence that those annotations were collected for this release.

\twocolumn[
\section{Full ImageReward Protocol Results}
\label{app:legacy_results}
\begin{minipage}{\textwidth}
\centering
\captionof{table}{Complete ImageReward results: PairAcc (PA, \%), NormGap (NG), and AUROC (AUC, \%). Hard/Mid/Easy use reference-rank gaps of 1/2/$\geq3$ (3,134/2,063/1,202 pairs). Trends need not be monotonic. The legacy Llama3.2V-11B Group-Rank row is flagged for order/template contamination, not a clean model gain.}
\label{tab:legacy_full_a}
\label{tab:legacy_full_b}
\footnotesize
\setlength{\tabcolsep}{2pt}
\renewcommand{\arraystretch}{1.0}
\begin{tabular}{lccc
>{\columncolor{hardred}}c>{\columncolor{hardred}}c>{\columncolor{hardred}}c
>{\columncolor{midyellow}}c>{\columncolor{midyellow}}c>{\columncolor{midyellow}}c
>{\columncolor{easyblue}}c>{\columncolor{easyblue}}c>{\columncolor{easyblue}}c}
\toprule
\multirow{2}{*}{\textbf{Method}} 
& \multicolumn{3}{c}{\textbf{Overall} ($n=6399$ pairs)} 
& \multicolumn{3}{c}{\cellcolor{hardred}\textbf{Hard} ($d{=}1$, $n=3134$)} 
& \multicolumn{3}{c}{\cellcolor{midyellow}\textbf{Mid} ($d{=}2$, $n=2063$)} 
& \multicolumn{3}{c}{\cellcolor{easyblue}\textbf{Easy} ($d{\geq}3$, $n=1202$)} \\
\cmidrule(lr){2-4}\cmidrule(lr){5-7}\cmidrule(lr){8-10}\cmidrule(lr){11-13}
& \textbf{PA}$\uparrow$ & \textbf{NG}$\uparrow$ & \textbf{AUC}$\uparrow$
& \textbf{PA}$\uparrow$ & \textbf{NG}$\uparrow$ & \textbf{AUC}$\uparrow$
& \textbf{PA}$\uparrow$ & \textbf{NG}$\uparrow$ & \textbf{AUC}$\uparrow$
& \textbf{PA}$\uparrow$ & \textbf{NG}$\uparrow$ & \textbf{AUC}$\uparrow$ \\
\midrule
\textit{Random baseline} & \textit{50.00} & \textit{0.000} & \textit{50.00} & \textit{50.00} & \textit{0.000} & \textit{50.00} & \textit{50.00} & \textit{0.000} & \textit{50.00} & \textit{50.00} & \textit{0.000} & \textit{50.00} \\
\midrule
CLIPScore                    & 56.79 & 0.089 & 60.68 & 53.57 & 0.050 & 55.95 & 59.09 & 0.109 & 63.52 & 61.23 & 0.153 & 67.64 \\
NIMA                         & 52.99 & 0.038 & 53.96 & 50.70 & 0.016 & 51.51 & 54.14 & 0.042 & 54.59 & 56.99 & 0.084 & 59.10 \\
HPSv2                        & 66.06 & 0.193 & 71.75 & 60.56 & 0.117 & 64.18 & 68.06 & 0.219 & 74.47 & 76.96 & 0.350 & 84.42 \\
PickScore                    & 62.73 & 0.157 & 67.97 & 58.49 & 0.099 & 61.77 & 63.65 & 0.169 & 69.71 & 72.21 & 0.286 & 79.62 \\
ImageReward                  & 65.15 & 0.194 & 71.72 & 59.60 & 0.120 & 64.46 & 68.06 & 0.224 & 75.14 & 74.63 & 0.333 & 82.46 \\
Q-Align (IQA)                & 54.60 & 0.061 & 56.91 & 52.58 & 0.039 & 54.14 & 55.31 & 0.064 & 57.62 & 58.65 & 0.115 & 62.75 \\
Q-Align (IAA)                & 55.18 & 0.071 & 57.82 & 52.23 & 0.041 & 54.21 & 56.52 & 0.080 & 59.34 & 60.57 & 0.132 & 64.36 \\
VQAscore                     & 56.52 & 0.080 & 59.18 & 54.44 & 0.049 & 55.81 & 57.83 & 0.092 & 60.66 & 59.73 & 0.142 & 65.20 \\
\midrule
\multicolumn{13}{c}{\textbf{Qwen3VL-4B}} \\
\midrule
Multi-Auction                & 60.56 & 0.139 & 65.58 & 56.54 & 0.090 & 61.52 & 62.34 & 0.156 & 67.18 & 67.97 & 0.239 & 71.70 \\
Group-Rank & 85.45 & 0.391 & 91.74 & 76.32 & 0.237 & 83.80 & 92.68 & 0.481 & 95.30 & 96.84 & 0.638 & 98.13 \\
Single-Value                 & 13.47 & 0.030 & 52.79 & 12.80 & 0.024 & 52.21 & 13.48 & 0.030 & 52.92 & 15.22 & 0.044 & 53.99 \\
Group-Budget                 & 27.82 & 0.100 & 58.79 & 25.78 & 0.066 & 55.98 & 29.04 & 0.112 & 59.97 & 31.03 & 0.167 & 63.77 \\
Single-Score                 & 40.43 & 0.111 & 61.24 & 37.05 & 0.068 & 57.19 & 41.59 & 0.129 & 63.17 & 47.25 & 0.192 & 68.09 \\
Multi-Judge                  & 45.80 & 0.125 & 62.71 & 42.25 & 0.079 & 58.68 & 47.02 & 0.145 & 64.28 & 53.00 & 0.212 & 69.92 \\
\midrule
\multicolumn{13}{c}{\textbf{Qwen3VL-8B}} \\
\midrule
Multi-Auction                & 52.76 & 0.042 & 55.79 & 51.47 & 0.037 & 54.91 & 53.32 & 0.042 & 55.92 & 55.16 & 0.055 & 57.55 \\
Group-Rank                   & 62.88 & 0.149 & 65.90 & 58.17 & 0.088 & 59.51 & 65.63 & 0.178 & 68.91 & 70.47 & 0.258 & 75.98 \\
Single-Value                 & 14.69 & 0.040 & 54.26 & 13.18 & 0.024 & 52.71 & 15.27 & 0.043 & 54.38 & 17.64 & 0.078 & 58.00 \\
Group-Budget                 & 54.60 & 0.088 & 59.77 & 51.21 & 0.051 & 56.10 & 56.42 & 0.103 & 61.58 & 60.32 & 0.159 & 65.99 \\
Single-Score                 & 30.49 & 0.020 & 51.96 & 29.77 & 0.019 & 51.89 & 31.12 & 0.021 & 52.13 & 31.28 & 0.023 & 51.77 \\
Multi-Judge                  & 49.04 & 0.114 & 61.72 & 45.10 & 0.067 & 56.64 & 48.48 & 0.125 & 69.07 & 60.00 & 0.215 & 66.67 \\
\midrule
\multicolumn{13}{c}{\textbf{Qwen3VL-30B}} \\
\midrule
Multi-Auction                & 42.12 & 0.307 & 83.11 & 34.08 & 0.201 & 77.95 & 45.32 & 0.350 & 85.07 & 57.57 & 0.507 & 91.00 \\
Group-Rank                   & 56.79 & 0.083 & 59.43 & 53.41 & 0.051 & 55.30 & 57.00 & 0.081 & 59.40 & 65.22 & 0.171 & 68.52 \\
Single-Value                 & 28.43 & 0.012 & 47.91 & 28.53 & 0.001 & 48.81 & 28.70 & 0.016 & 47.58 & 27.70 & 0.030 & 46.17 \\
Group-Budget                 & 59.74 & \textbf{0.453} & 88.00 & 38.49 & \textbf{0.265} & 71.73 & 72.91 & \textbf{0.584} & \textbf{95.36} & 92.53 & \textbf{0.718} & \textbf{99.72} \\
Single-Score                 & 25.64 & 0.038 & 54.32 & 24.66 & 0.024 & 52.84 & 25.74 & 0.047 & 55.01 & 28.04 & 0.061 & 56.92 \\
Multi-Judge                  & 32.52 & 0.112 & 60.81 & 29.32 & 0.072 & 56.82 & 34.42 & 0.132 & 62.87 & 37.60 & 0.183 & 67.31 \\
\midrule
\multicolumn{13}{c}{\textbf{Kimi-K2.5}} \\
\midrule
Multi-Auction                & 46.29 & 0.058 & 56.75 & 44.83 & 0.039 & 54.75 & 47.02 & 0.075 & 58.50 & 48.84 & 0.076 & 58.86 \\
Group-Rank                   & 70.65 & 0.231 & 73.79 & 65.79 & 0.149 & 66.41 & 73.39 & 0.266 & 76.74 & 78.62 & 0.389 & 85.41 \\
Single-Value                 & 27.86 & 0.077 & 57.03 & 25.05 & 0.049 & 54.48 & 29.28 & 0.091 & 58.06 & 32.78 & 0.125 & 61.67 \\
Group-Budget                 & 41.18 & 0.031 & 41.77 & 40.46 & 0.013 & 47.40 & 41.83 & 0.037 & 39.05 & 41.93 & 0.070 & 32.99 \\
Single-Score                 & 40.08 & 0.131 & 63.59 & 35.67 & 0.077 & 58.03 & 42.07 & 0.155 & 66.42 & 48.17 & 0.233 & 72.60 \\
Multi-Judge                  & 39.69 & 0.121 & 62.38 & 36.22 & 0.076 & 57.72 & 40.96 & 0.137 & 64.68 & 46.59 & 0.209 & 70.07 \\
\midrule
\multicolumn{13}{c}{\textbf{Gemini-3-Flash}} \\
\midrule
Multi-Auction                & 55.77 & 0.082 & 59.02 & 54.34 & 0.049 & 56.23 & 55.74 & 0.094 & 59.63 & 59.57 & 0.145 & 64.90 \\
Group-Rank                   & 65.71 & 0.180 & 69.14 & 60.66 & 0.113 & 62.45 & 67.77 & 0.197 & 70.65 & 75.37 & 0.326 & 81.80 \\
Single-Value                 & 50.71 & 0.083 & 58.97 & 47.93 & 0.048 & 55.31 & 51.77 & 0.096 & 60.24 & 56.16 & 0.151 & 66.28 \\
Group-Budget                 & 64.49 & 0.148 & 65.09 & 60.11 & 0.090 & 59.39 & 65.92 & 0.161 & 66.61 & 73.46 & 0.278 & 76.43 \\
Single-Score                 & 54.56 & 0.128 & 64.55 & 51.12 & 0.076 & 59.29 & 55.16 & 0.145 & 66.07 & 62.48 & 0.238 & 74.55 \\
Multi-Judge                  & 61.07 & 0.157 & 67.91 & 57.12 & 0.095 & 61.71 & 62.29 & 0.178 & 70.02 & 69.30 & 0.284 & 79.09 \\
\midrule
\multicolumn{13}{c}{\textbf{Llama3.2V-11B}} \\
\midrule
Multi-Auction                & 49.67 & 0.129 & 64.57 & 46.86 & 0.082 & 61.81 & 52.00 & 0.150 & 66.22 & 53.00 & 0.215 & 68.36 \\
Group-Rank                   & \textbf{85.45} & 0.391 & \textbf{91.74} & \textbf{76.32} & 0.237 & \textbf{83.80} & \textbf{92.68} & 0.481 & 95.30 & \textbf{96.84} & 0.638 & 98.13 \\
Single-Value                 & 15.87 & 0.016 & 49.29 & 16.29 & 0.003 & 50.11 & 15.89 & 0.015 & 49.30 & 14.75 & 0.050 & 47.10 \\
Group-Budget                 & 29.04 & 0.047 & 64.60 & 24.76 & 0.020 & 62.73 & 31.07 & 0.057 & 65.57 & 36.69 & 0.103 & 67.50 \\
Single-Score                 & 29.16 & 0.023 & 52.12 & 28.14 & 0.020 & 51.62 & 30.20 & 0.026 & 52.88 & 30.03 & 0.025 & 52.01 \\
Multi-Judge                  & 20.69 & 0.018 & 52.23 & 19.75 & 0.010 & 50.99 & 21.52 & 0.026 & 53.30 & 21.71 & 0.029 & 53.66 \\
\bottomrule

\end{tabular}
\end{minipage}
]

\section{Probability Reproducibility and Cross-Validation}
\label{app:probability_details}
We select temperature by minimizing calibration log loss over 4,000 logarithmically spaced candidates on $[0.05,200]$, obtaining $T=51.623$. Numerical stabilization clips logits to $[-60,60]$ and probabilities to $[10^{-7},1-10^{-7}]$ for log-loss computation. The held-out result is Brier 0.2226 (95\% session-cluster interval [0.2138, 0.2316]), log loss 0.6336 ([0.6141, 0.6536]), and ECE-10 0.0299. Intervals use 2,000 held-out-session bootstrap resamples.

Five-fold session-grouped cross-validation gives every resolved question one out-of-fold probability: Brier 0.2306 and log loss 0.6516, compared with 0.2503 and 0.6938 for a training-fold prevalence baseline. Paired session-cluster intervals for the differences are [-0.0251, -0.0147] and [-0.0543, -0.0309], respectively. The current probability experiment is confined to this subset and evaluator; cross-source probability replication remains untested.

\section{Secondary Partitions}
\label{app:partition_details}
The overall-rating split uses absolute differences of 0, 1, 2, and at least 3 across all differently ranked pairs; it is not a subdivision of rank-gap Hard. The group-rank alternative assigns prompt groups by reference-rank range. The model-score rule uses tertiles of evaluator score differences between the reference top two images; the dual filter combines rank and score criteria. All valid pairs within an assigned group are evaluated.

\begin{table}[htbp]
\caption{Overall-rating-gap analysis on ImageReward. PairAcc and AUROC (\%) are unweighted means over all eight traditional evaluators in the legacy audit, computed from archived rounded point estimates. Counts refer to differently ranked pairs: equal ratings do not imply a reference-ranking tie.}
\label{tab:rating_gap_summary}
\centering
\small
\setlength{\tabcolsep}{4pt}
\renewcommand{\arraystretch}{1.05}
\begin{tabular}{lrrr}
\toprule
Rating gap & Pairs & PairAcc & AUROC \\
\midrule
0 & 2,799 & 55.11 & 57.61 \\
1 & 2,769 & 59.16 & 62.29 \\
2 & 631 & 66.96 & 73.08 \\
$\geq3$ & 200 & 78.19 & 86.71 \\
\bottomrule
\end{tabular}

\end{table}

\begin{table}[htbp]
\caption{Partition sensitivity on ImageReward: mean AUROC (\%) over the same eight traditional evaluators; E$-$H gives the percentage-point difference. Means use archived rounded estimates. Stratum membership and coverage differ across rules; model-based assignments also depend on the evaluator. See Section~\ref{sec:partition_sensitivity}.}
\label{tab:protocol_sensitivity_summary}
\centering
\small
\setlength{\tabcolsep}{4pt}
\renewcommand{\arraystretch}{1.05}
\begin{tabular}{lrrr}
\toprule
Partition rule & Hard & Easy & E$-$H \\
\midrule
Pair rank gap & 57.75 & 70.69 & +12.94 \\
Group rank range & 61.26 & 63.45 & +2.19 \\
Model score gap & 59.64 & 64.12 & +4.48 \\
Dual filter & 53.90 & 63.40 & +9.50 \\
\bottomrule
\end{tabular}

\end{table}

\end{document}